%% file: main.tex
\documentclass[10pt,twocolumn,letterpaper]{article}

\usepackage[pagenumbers]{cvpr} %

\input{preamble}
\usepackage[normalem]{ulem}

\usepackage{multirow}

\usepackage{microtype}
\makeatletter
\renewcommand\paragraph{\@startsection{paragraph}{4}{\z@}{0.9ex plus 0.3ex minus 0.2ex}{-1em}{\normalsize\bfseries}}
\makeatother

\definecolor{cvprblue}{rgb}{0.21,0.49,0.74}
\usepackage[pagebackref,breaklinks,colorlinks,allcolors=cvprblue]{hyperref}

\def\confName{CVPR}
\def\confYear{2027}

\title{Beyond Mask Confidence: Independent Multimodal Verification for Language-Grounded Segmentation}

\author{Parsa Esmaeilkhani \qquad Longin Jan Latecki\\
Temple University\\
Philadelphia, USA\\
{\tt\small parsa.esmaeilkhani@temple.edu \qquad latecki@temple.edu}
}

\begin{document}
\maketitle

\begin{abstract}

Tool-calling agents depend on visual predictions for downstream reasoning and action, yet language-grounded segmenters can return confidently incorrect masks, including masks of the wrong object. This creates a verification problem at deployment: determine whether a candidate mask accurately covers the intended object without access to ground truth. We introduce an independent multimodal large language model (MLLM)-based auditor that estimates mask IoU from the image, referring expression, and candidate mask alone, without generator-specific information.
On actual segmentation-model outputs, our task-trained 7B auditor outperforms native confidence scores, learned baselines, and general-purpose MLLMs used as zero-shot IoU judges. We further show that explicitly supplying a grounding signal derived from the original backbone's language-conditioned attention improves verification beyond fine-tuning alone. Trained on masks from a single segmentation model, the auditor also generalizes without retraining to unseen generators and datasets with more complex referring expressions. 
To evaluate its impact on downstream tasks, we use the auditor to check segmentation masks produced by SpatialClaw, rejecting unreliable masks and prompting the agent to try again. After additional fine-tuning on VISOR training data, the auditor improves hand–object contact task success from 39.8\% to 47.4\%, without retraining the agent. These results demonstrate that independent, language-aware mask verification can improve both the reliability of segmentation outputs and their use in downstream agentic tasks.

\noindent{\raggedright Code: \href{https://github.com/ParsaKhani/beyond-mask-confidence}{\footnotesize\texttt{github.com/ParsaKhani/beyond-mask-confidence}}\par}
\end{abstract}

\vspace{-3mm}
\section{Introduction}
\vspace{-2mm}

Tool-calling agents rely on visual models to connect language instructions with the objects and geometry of a scene. In systems such as SpatialClaw, segmentation masks support subsequent spatial measurements and action decisions~\cite{cho2026spatialclawrethinkingactioninterface}; language-grounded masks also guide robotic manipulation~\cite{huang2025robogroundroboticmanipulationgrounded}. An incorrect mask can therefore compromise downstream reasoning even when the agent's overall plan is sensible. Reliable tool use requires the agent to decide whether a returned mask is accurate enough to pass to the next step, or should be rejected and another prediction requested. \emph{How can an agent make this decision without access to the ground-truth mask?}

\begin{figure}[hbtp]
    \centering
    \includegraphics[width=0.8\linewidth]
        {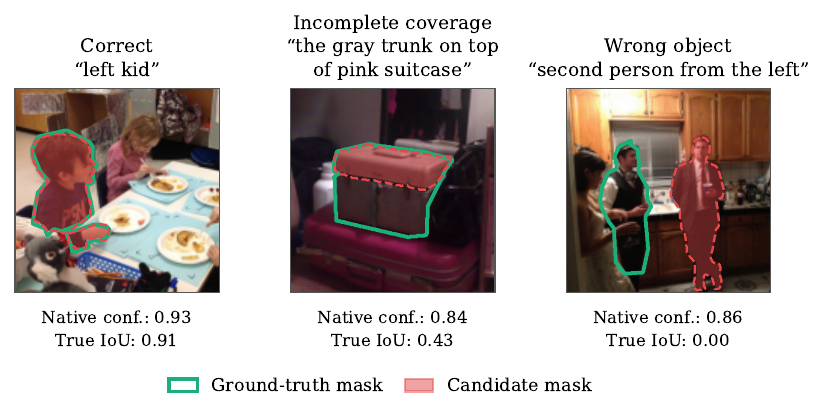}
\caption{\textbf{Failure modes.} A correct mask, a geometric error, and a semantic error (wrong object). Green: ground truth; red: SAM3-I mask. Both wrong masks get high SAM3-I confidence.}
    \label{fig:failure-modes}
    \vspace{-2mm}
\end{figure}

Language-grounded segmentation can fail
in two fundamentally different ways. A model may
identify the correct referent but produce an incomplete
or spatially inaccurate mask, resulting in a
\emph{geometric error}. Alternatively, it may produce
a visually plausible mask for the wrong object,
resulting in a \emph{semantic grounding error}.
To estimate how likely such failures can occur in practice, we evaluated SAM3-I~\cite{li2026sam3isegmentinstructions}. 
Among 10,834 SAM3-I predictions on RefCOCO val, 13.8\% have
IoU below 0.5. Of these incorrect masks, 82.2\% have
near-zero overlap with ground truth (IoU $< 0.1$), while
17.8\% have partial overlap ($0.1 \leq \mathrm{IoU} < 0.5$).
Near-zero overlap may result from selecting the wrong object
or from severe geometric errors.
Reliable verification must therefore assess
both whether the correct object was selected and
whether it was accurately segmented.
Fig.~\ref{fig:failure-modes} illustrates both failure
modes alongside a correct prediction.

Two readily available checks are the segmenter's native confidence score and a general-purpose multimodal large language model (MLLM) prompted to judge the mask. Neither provides a guarantee of correct language grounding. Native scores are produced within the segmentation pipeline, and the incorrect masks in Fig.~\ref{fig:failure-modes} receive high confidence. An MLLM can inspect the image, expression, and mask together, but its general multimodal capabilities do not automatically yield reliable verification. Our experiments show that both native confidence scores and zero-shot MLLM judges make less reliable mask acceptance decisions than a task-trained auditor. These results motivate learning a dedicated verifier for the outputs of segmentation tools.

Prior work has explored learned mask-IoU prediction~\cite{huang2019mask}, reference-free quality estimation~\cite{valindria2017reverse}, and in-context variants~\cite{cosarinsky2025incontext}, largely without explicitly verifying consistency with a referring expression. The closest work, MQA-RefAVS~\cite{zhou2026audit}, trains an MLLM auditor for language-referred audio-visual segmentation. Its main quality-assessment benchmark uses masks constructed from ground truth, and it also demonstrates correction of actual segmentation-model predictions. 
Our work targets independent mask verification within tool-calling agents, where acceptance decisions affect subsequent reasoning and task completion. We therefore evaluate both verification accuracy on real image-based segmentation outputs under generator and dataset shift and its effect on downstream task success. This last question requires evaluation within the agent: rejecting an incorrect mask can help, but rejecting a correct mask can trigger an unnecessary retry and introduce a new error.

To address this gap, we introduce an \emph{independent auditor} that verifies language-grounded segmentation masks. Given an image, a referring expression, and a candidate mask, the auditor estimates its intersection-over-union (IoU) with the unknown ground-truth mask using only these inputs, without access to the ground-truth mask or internal information from the mask generator at inference time. This explicitly separates generation from verification: one model produces the segmentation, while an independent model determines whether that prediction should be trusted. The resulting quality estimate can be used both to assess mask accuracy and to decide whether a prediction should be accepted or rejected before being passed downstream.

We instantiate the auditor by LoRA fine-tuning a 7B MLLM to predict IoU from the original image, referring expression, and candidate-mask visualization. We further investigate whether explicitly exposing grounding information already implicit in the backbone improves verification. From the original frozen backbone, we derive \emph{PMass}, the fraction of language-conditioned visual attention falling within the candidate mask, and provide this scalar as an additional input when fine-tuning an attention-prior variant. Although this signal comes from the same MLLM backbone, making it explicit improves verification beyond fine-tuning alone.

We evaluate the auditor in three settings. For mask verification, the auditor, trained on SAM3-I predictions and synthetic mask perturbations from RefCOCO~\cite{yu2016modeling}, is tested on masks from two unseen generators, X-SAM~\cite{wang2026xsamsegmentsegmentation} and LISA~\cite{lai2024lisa}, and on two harder datasets, ReasonSeg~\cite{lai2024lisa} and ConverSeg~\cite{sahoo2026conversational}, against generator confidence, learned baselines, and zero-shot MLLMs, all at thresholds calibrated on held-out training data. It rejects most bad masks while keeping most good ones and has the highest macro F1 on every generator and dataset; in domain, it reaches $0.870$ ($0.907$ with PMass), compared with $0.691$ for native confidence. As a mask gate inside the SpatialClaw agent~\cite{cho2026spatialclawrethinkingactioninterface}, fine-tuned on VISOR training data for egocentric hand--object contact (a task not covered by RefCOCO), the auditor raises the agent's success rate from $39.8\%$ to $47.4\%$ without retraining the agent. To test whether it reads the expression, we use it to pick the referred object among all instances of one category: it picks the right one in $65.3\%$ of cases, against $32.2\%$ for CLIP similarity, and its estimate changes when only the expression is changed to name another object.

Our main contributions are:
\begin{itemize}
\item We demonstrate that general-purpose multimodal capabilities do not automatically translate into reliable verification of language-grounded segmentation masks. On actual segmentation-model outputs, our task-trained 7B auditor outperforms its zero-shot backbone, other general-purpose MLLM judges, and the segmenters' native confidence scores, providing more reliable mask acceptance decisions.

\item We show that explicitly providing a grounding signal derived from the MLLM's own attention improves verification beyond fine-tuning alone. Although the grounding information originates in the auditor's MLLM backbone, explicitly summarizing it as the fraction of language-conditioned visual attention falling within the candidate mask provides additional performance gains.

\item We demonstrate that an auditor trained on SAM3-I masks from RefCOCO transfers without retraining to unseen mask generators, X-SAM and LISA, and to datasets with more complex expressions, ReasonSeg and ConverSeg. Same-category instance selection and text-swap experiments further demonstrate that its judgments depend on the referring expression.

\item We demonstrate practical utility by integrating the auditor into SpatialClaw. After fine-tuning on VISOR training data, the auditor increases hand--object contact task success from 39.8\% to 47.4\%.
\end{itemize}

\vspace{-3mm}
\section{Problem Formulation}
\label{sec:problem}
\vspace{-2mm}

Let $I$ denote an image, $T$ a referring expression, and
$G$ a language-conditioned segmentation model that produces
a candidate mask $M=G(I,T)$. Let $M^{\mathrm{GT}}$ denote the
ground-truth mask corresponding to $T$. We define the true
quality of the candidate mask as
\[
q = \operatorname{IoU}(M,M^{\mathrm{GT}})
  = \frac{|M\cap M^{\mathrm{GT}}|}
         {|M\cup M^{\mathrm{GT}}|}.
\]
Our goal is to learn an independent auditor that predicts
this quality, $\hat{q}=A(I,T,M)$. While computing the true
IoU requires ground truth, the auditor estimates it using
only the image, referring expression, and candidate mask,
without accessing the generator's internal representations
or confidence scores.

For downstream applications, the predicted quality can
serve as a continuous reliability estimate or be thresholded
to decide whether a candidate mask should be accepted for
further processing. We call a mask \emph{good} if its true IoU
is at least $0.5$, an established evaluation criterion in object
detection and instance segmentation~\cite{everingham2010pascal,
lin2014microsoft}, and define $y = \mathbf{1}_{\{q \geq 0.5\}}$.
This cutoff only defines the ground-truth label; it is not the
accept threshold. A method that produces a score $\hat{q}$ accepts
a mask when $\hat{q} \geq \tau_m$, giving the decision
$\hat{y} = \mathbf{1}_{\{\hat{q} \geq \tau_m\}}$. The threshold $\tau_m$
is specific to each method and is selected on held-out training data
(Section~\ref{sec:setup}), so that every method is evaluated at its own
operating point rather than at a shared fixed cutoff such as $0.5$.
Detailed evaluation metrics are defined in Section~\ref{sec:metrics}.

\vspace{-3mm}
\section{The Independent Auditor}
\label{sec:method}
\vspace{-2mm}

\subsection{Multimodal Auditor}
\label{sec:auditor}

We instantiate the auditor using Qwen2.5-VL-7B-Instruct \citealp{bai2025qwen2} with LoRA fine-tuning. For each candidate mask, the MLLM receives the original image, the referring expression, and a second view of the image with the candidate mask overlaid. Providing both images allows the auditor to examine the referred object and assess the spatial extent of the proposed segmentation.

\begin{figure*}[t]
\centering
\includegraphics[width=0.9\linewidth] {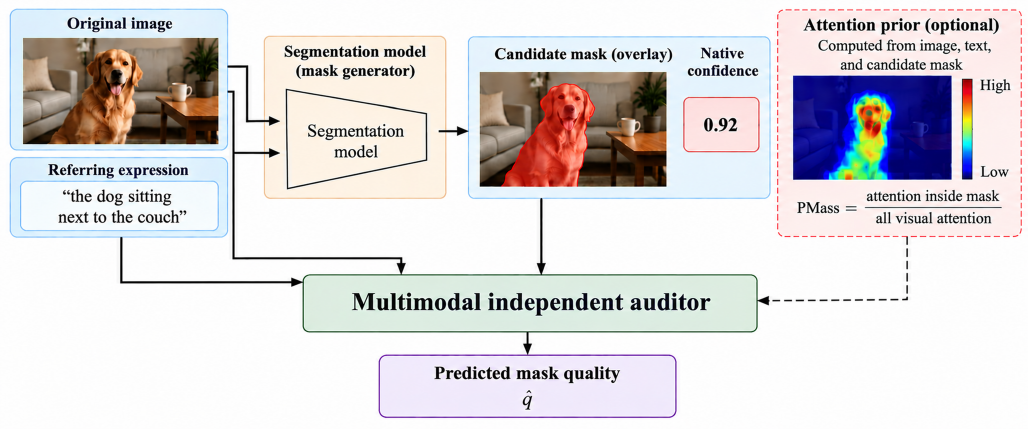}
\caption{\textbf{Independent mask-quality auditing.} A generator produces a candidate mask from an image and an expression. The auditor estimates its IoU from the image, the expression, and the mask overlay alone, without the generator's confidence. The attention-prior variant is fine-tuned with PMass, derived from language-conditioned attention.}
\label{fig:method-overview}
\end{figure*}

We formulate mask-quality estimation as a next-token prediction task. During training, the prompt asks the MLLM to estimate the IoU of the highlighted mask with the object described by the referring expression. We compute the true IoU using the candidate mask and its ground-truth mask and provide this value as the target textual response. The model is fine-tuned using the standard autoregressive language-modeling objective to predict the tokens representing this numerical value. At inference time, the MLLM generates an IoU estimate from the image, referring expression, and candidate-mask visualization, without access to ground truth or generator-specific information. 
Fig.~\ref{fig:method-overview} illustrates the auditing
framework and its attention-prior variant.

\subsection{Training Data Construction with Diverse Mask Errors}
\label{sec:failure-aware}

The candidate masks generated by SAM3-I on RefCOCO are strongly skewed toward high-quality predictions. The full training pool contains 118,624 masks, of which 102,761 have IoU $\geq 0.5$ and only 15,863 have IoU $<0.5$. Directly training on this distribution therefore provides comparatively few examples of segmentation failures.

We construct a training set that preserves diversity among good masks while increasing coverage of challenging mask errors.
We retain all 15,863 naturally occurring bad masks, sample 51,380 good masks, and generate 15,000 additional challenging bad masks by perturbing high-quality masks. The perturbations include truncation, region removal, region addition or leakage, spatial shifts, erosion, and dilation. Their strength is adjusted so that the resulting masks primarily fall in the challenging IoU range $[0.2,0.5)$, close to the acceptance boundary.

The resulting training set contains 82,243 examples, with 51,380 good masks and 30,863 bad masks. This construction increases exposure to realistic and near-threshold failures without discarding most of the diversity among high-quality examples. We later compare this training strategy with training on the full dataset. The 5{,}000 RefCOCO-train samples used for threshold calibration (Section~\ref{sec:setup}) are disjoint from this training set: no calibration sample is used for training.

\subsection{Attention-Mass Grounding Signal}
\label{sec:pmass}

Prior work has shown that visual grounding in MLLMs can be concentrated in a small subset of attention heads~\cite{kang2025your}. Averaging attention across all heads may therefore dilute localized grounding signals, motivating us to identify whether a grounding head provides complementary information for mask verification.

We define \emph{PMass} as the fraction of language-conditioned visual attention that falls inside the candidate mask. We compute PMass using the original, frozen Qwen2.5-VL-7B-Instruct model, not the fine-tuned auditor. The selected head and the attention-producing model remain fixed when PMass is supplied to the auditor. To identify the relevant language tokens, we process the referring expression using spaCy, which assigns part-of-speech tags to individual words. We select content-bearing words, including nouns, proper nouns, adjectives, and verbs, and map them to their corresponding MLLM token positions. Let $\mathcal{Q}(T)$ denote the selected language tokens, $\mathcal{V}$ the set of all visual tokens, and $\mathcal{V}(M)$ the visual tokens corresponding to candidate mask $M$. For layer $\ell$ and attention head $h$, PMass is defined as
\[
\operatorname{PMass}_{\ell,h}(M,T)
=
\frac{1}{|\mathcal{Q}(T)|}
\sum_{t\in\mathcal{Q}(T)}
\frac{
\sum_{i\in\mathcal{V}(M)} a^{(\ell,h)}_{t,i}
}{
\sum_{i\in\mathcal{V}} a^{(\ell,h)}_{t,i}
},
\]
where $a^{(\ell,h)}_{t,i}$ denotes the attention from language token $t$ to visual token $i$. For each selected language token, we calculate the proportion of its visual attention that falls inside the candidate mask and then average these proportions across the selected tokens. 

We select an attention head using two disjoint subsets of
RefCOCO training data. First, we rank all heads by their
average PMass within ground-truth masks and retain the
top candidates. For each shortlisted head, we then compute
PMass within SAM3-I-generated masks and measure its
correlation with the true IoU between these masks and
ground truth. We select the head with the highest
correlation (layer 16, head 1) for all subsequent
experiments. Further details are provided in
the supplementary material.
Fig.~\ref{fig:pmass-examples} visualizes attention from
the selected head for a correct SAM3-I mask: attention concentrates within the referred object, resulting in a high PMass score (a second example is in the supplementary material).
 
\begin{figure}[t]
    \centering
    \includegraphics[width=0.8\linewidth]{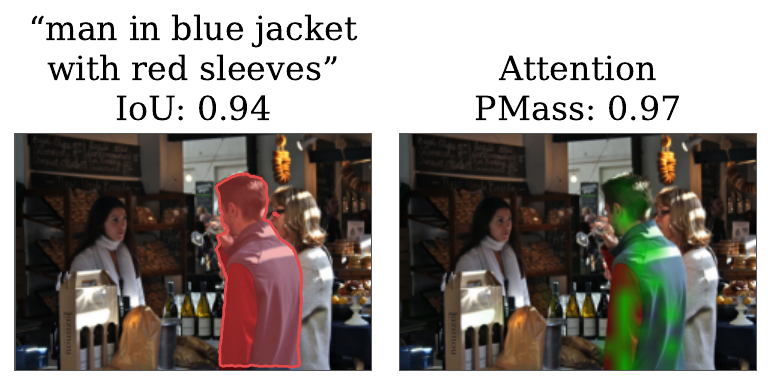}
    \caption{\textbf{Attention inside the candidate mask.} Left: SAM3-I mask; right: language-conditioned attention of the selected head. PMass is the share of attention inside the mask.}
    \label{fig:pmass-examples}
    \vspace{-2mm}
\end{figure}

We investigate PMass both as a standalone mask-quality signal and as an additional input to the learned auditor.  For the latter, we construct an \emph{attention-prior variant} by explicitly including the scalar PMass value in the MLLM's textual prompt alongside the original image, referring expression, and candidate-mask visualization, as illustrated in
Fig.~\ref{fig:method-overview}. This variant is fine-tuned using the same next-token IoU-prediction objective as the base auditor, allowing us to examine whether explicitly providing internal grounding information improves mask-quality estimation. 
\vspace{-3mm}
\section{Experimental Setup}
\label{sec:setup}
\vspace{-2mm}

\paragraph{Datasets and mask generators.}
We consider three mask generators: SAM3-I, an instruction-following extension of SAM 3~\cite{carion2026sam3}; X-SAM, an MLLM-based segmentation framework; and LISA-7B~\cite{lai2024lisa}. We train our auditor only on curated SAM3-I masks from RefCOCO train, as described in Section~\ref{sec:failure-aware}. On RefCOCO val, we evaluate in-domain performance using SAM3-I and cross-generator generalization using the unseen X-SAM and LISA. We further evaluate on benchmarks with more implicit language: ReasonSeg test, with X-SAM and LISA masks, and ConverSeg~\cite{sahoo2026conversational}, with X-SAM and LISA masks. ReasonSeg shifts the image distribution and the language, and its expressions are more implicit and reasoning-oriented than those in RefCOCO. ConverSeg uses COCO images, none of which occur in our training data, but its prompts are defined by affordances, functions, physical reasoning, relations, and spatial concepts. 

\paragraph{Baselines.}
We compare against six baselines: the mask generator's
native confidence; PMass, our attention-based score;
CLIP similarity between the referring expression and the
masked image region; zero-shot Qwen2.5-VL-7B-Instruct and the larger zero-shot Gemma-4-26B-A4B~\cite{gemma4modelcard}, both prompted with the same image, mask overlay, and expression to estimate mask IoU without fine-tuning; and a
supervised CLIP regressor. The regressor concatenates
CLIP embeddings \cite{radford2021learning} of the original image, masked foreground,
and referring expression with a mask-area feature, then
predicts IoU using a small MLP with frozen CLIP encoders.
It is trained on SAM3-I masks from RefCOCO using true IoU
as supervision. 
We also examine transfer of the released MQA-RefAVS auditor~\cite{zhou2026audit} to our image-only inputs using a repeated static image and silent audio. Its near-chance AUROC under this adaptation must be interpreted in light of the missing temporal and audio information, rather than as a matched comparison in its intended audio-visual setting (supplementary material). We additionally evaluate our auditor with the attention-prior
variant described in Section~\ref{sec:pmass}. In these mask-verification comparisons, the zero-shot MLLM judges produce numerical IoU estimates, which we threshold using the calibration procedure below.

\paragraph{Accept thresholds.}
Accept decisions are made at a method-specific threshold rather than at a single cutoff. The learned and zero-shot scores (the auditor, PMass, CLIP similarity, zero-shot Qwen2.5-VL, and the CLIP regressor) are thresholded once, on SAM3-I masks of 5{,}000 held-out RefCOCO-train samples that are disjoint from the auditor's training set, by maximizing macro F1, and are then frozen for all generators and datasets. Native confidence is generator-specific and has a different scale for each generator, so its threshold is selected in the same way on that generator's own masks of the same samples. Gemma-4-26B-A4B is thresholded in the same way on the held-out RefCOCO-train split, giving $0.05$. 
All calibrated thresholds are listed in the supplementary material.

\paragraph{Evaluation Metrics.}
\label{sec:metrics}
We report mean absolute error (MAE) and Pearson correlation with ground truth IoU
for continuous quality estimation. 
For mask acceptance,
we report recall, specificity, and macro F1.
Recall measures the fraction of good masks correctly accepted
($\mathrm{TP}/(\mathrm{TP}+\mathrm{FN})$), while specificity
measures the fraction of bad masks correctly rejected
($\mathrm{TN}/(\mathrm{TN}+\mathrm{FP})$).
Ideally, we want high recall and high specificity, which is reflected in macro F1 score.
We also report AUROC for threshold-free discrimination.

\section{Results}
\label{sec:results}

We first evaluate mask verification in domain, on two unseen mask generators (X-SAM and LISA-7B), and on two harder datasets (ReasonSeg and ConverSeg) (Sec.~\ref{sec:res-verification}). We then use the auditor inside an agent (Sec.~\ref{sec:res-agent}) and to pick the referred instance among same-category objects (Sec.~\ref{sec:res-instance}), and end with threshold-free and qualitative analysis (Sec.~\ref{sec:res-analysis}). All experiments use the RefCOCO-trained auditor without adaptation, except the VISOR experiment, which fine-tunes it on VISOR training data.

\subsection{Mask Verification}
\label{sec:res-verification}

\paragraph{In-domain performance.}
Table~\ref{tab:refcoco-main}(a) evaluates SAM3-I masks on RefCOCO val, with every method at its own calibrated threshold. The strongest baseline, native confidence, reaches a macro F1 of $0.691$ (recall $0.901$, specificity $0.501$), and the larger zero-shot Gemma-4-26B-A4B reaches only $0.560$. Our auditor achieves recall of $0.964$ and specificity of $0.774$, yielding a macro F1 of $0.870$. \textbf{In domain, the auditor beats every baseline, including the zero-shot Gemma-4-26B-A4B, by at least $0.18$ macro F1.}

At these thresholds, native confidence accepts $49.9\%$ of incorrect SAM3-I masks, compared with $22.6\%$ for the auditor, and $96.4\%$ of the masks the auditor accepts are correct ($91.9\%$ for native confidence), while it still accepts $96.4\%$ of all correct masks (supplementary material).

\paragraph{Cross-generator generalization.}
We next evaluate the same auditor on masks from two generators it never saw during training. On X-SAM masks from RefCOCO val (Table~\ref{tab:refcoco-main}(b)), our auditor generalizes to the unseen generator, achieving a macro F1 of $0.741$, compared with $0.666$ for the strongest baseline, X-SAM's own confidence. It retains $96.3\%$ of correct masks while rejecting $56.1\%$ of incorrect ones, compared with $44.6\%$ rejected by native confidence. Table~\ref{tab:refcoco-main}(c) also reports LISA-7B, whose masks are much worse ($24.4\%$ of RefCOCO val masks have IoU below $0.5$, versus $5.6\%$ for X-SAM). On LISA masks, the auditor reaches a macro F1 of $0.873$, compared with $0.805$ for LISA's own confidence: it keeps $97.8\%$ of correct masks, while native confidence rejects slightly more incorrect ones ($75.5\%$ vs.\ $71.4\%$) but keeps only $88.2\%$ of correct ones. The zero-shot Gemma-4-26B-A4B reaches only $0.472$ on X-SAM and $0.598$ on LISA masks. \textbf{Trained only on SAM3-I masks, the auditor transfers to unseen mask generators without retraining.}

\begin{table}[t]
\centering
\small
\setlength{\tabcolsep}{3pt}
\caption{\textbf{RefCOCO val:} in domain (SAM3-I) and on unseen generators (X-SAM, LISA-7B). The auditor is trained only on SAM3-I masks. All methods at calibrated thresholds; best in bold.}
\label{tab:refcoco-main}
\resizebox{\ifdim\width>\columnwidth\columnwidth\else\width\fi}{!}{%
\begin{tabular}{lccccc}
\toprule
Method & MAE & Pearson $r$ & Recall & Spec. & Macro F1 \\
\midrule
\multicolumn{6}{l}{\textbf{(a) SAM3-I: In-domain evaluation}} \\
\midrule
Native confidence
    & 0.156 & 0.492 & 0.901 & 0.501 & 0.691 \\
Attention-PMass
    & 0.369 & 0.375 & 0.881 & 0.475 & 0.663 \\
CLIP similarity
    & 0.613 & 0.049 & 0.922 & 0.130 & 0.528 \\
Zero-shot Qwen2.5-VL
    & 0.199 & 0.032 & 0.928 & 0.072 & 0.495 \\
Supervised CLIP regressor
    & 0.171 & 0.436 & 0.909 & 0.400 & 0.656 \\
Zero-shot Gemma-4-26B-A4B
    & 0.361 & 0.219 & 0.683 & 0.602 & 0.560 \\
\midrule
Auditor (Ours)
    & 0.091 & 0.776 & 0.964 & 0.774 & 0.870 \\
Auditor + attention prior (Ours)
    & \textbf{0.080} & \textbf{0.808}
    & 0.981 & 0.809 & \textbf{0.907} \\

\midrule
\multicolumn{6}{l}{\textbf{(b) X-SAM: Cross-generator evaluation}} \\
\midrule
Native confidence
    & 0.135 & 0.365 & 0.945 & 0.446 & 0.666 \\
Attention-PMass
    & 0.407 & 0.255 & 0.867 & 0.432 & 0.573 \\
CLIP similarity
    & 0.674 & 0.050 & 0.914 & 0.108 & 0.507 \\
Zero-shot Qwen2.5-VL
    & 0.146 & 0.051 & 0.934 & 0.072 & 0.502 \\
Supervised CLIP regressor
    & 0.142 & 0.290 & 0.891 & 0.353 & 0.572 \\
Zero-shot Gemma-4-26B-A4B
    & 0.386 & 0.145 & 0.664 & 0.572 & 0.472 \\
\midrule
Auditor (Ours)
    & 0.087 & 0.538 & 0.963 & 0.561 & 0.741 \\
Auditor + attention prior (Ours)
    & \textbf{0.079} & \textbf{0.568}
    & 0.973 & 0.615 & \textbf{0.783} \\

\midrule
\multicolumn{6}{l}{\textbf{(c) LISA-7B: Cross-generator evaluation}} \\
\midrule
Native confidence
    & 0.187 & 0.721 & 0.882 & 0.755 & 0.805 \\
Attention-PMass
    & 0.310 & 0.515 & 0.889 & 0.565 & 0.734 \\
CLIP similarity
    & 0.528 & 0.224 & 0.921 & 0.184 & 0.550 \\
Zero-shot Qwen2.5-VL
    & 0.233 & 0.136 & 0.927 & 0.141 & 0.524 \\
Supervised CLIP regressor
    & 0.182 & 0.603 & 0.894 & 0.568 & 0.739 \\
Zero-shot Gemma-4-26B-A4B
    & 0.327 & 0.258 & 0.735 & 0.488 & 0.598 \\
\midrule
Auditor (Ours)
    & 0.117 & 0.810 & 0.978 & 0.714 & 0.873 \\
Auditor + attention prior (Ours)
    & \textbf{0.082} & \textbf{0.854} & 0.972 & 0.776 & \textbf{0.892} \\
\bottomrule
\end{tabular}}
\end{table}

\begin{table}[t]
\centering
\small
\setlength{\tabcolsep}{3pt}
\caption{\textbf{Generalization to unseen generators and datasets.} The auditor is trained only on SAM3-I masks from RefCOCO; here it judges X-SAM and LISA-7B masks on ReasonSeg test and ConverSeg (by concept). Macro F1 at calibrated thresholds. Ent.: entities; Aff.: affordances; Phys.: physics; Rel.: relations; Spat.: spatial.}
\label{tab:reasonseg-main}
\resizebox{\columnwidth}{!}{%
\begin{tabular}{lc|cccccc}
\toprule
 & ReasonSeg & \multicolumn{6}{c}{ConverSeg} \\
\cmidrule(lr){3-8}
Method & test & Ent. & Aff. & Phys. & Rel. & Spat. & All \\
\midrule
\multicolumn{8}{l}{\textbf{(a) X-SAM masks}} \\
\midrule
Native confidence         & 0.488 & 0.622 & 0.640 & 0.640 & 0.636 & 0.658 & 0.645 \\
Attention-PMass           & 0.643 & 0.703 & 0.694 & 0.673 & 0.695 & 0.715 & 0.703 \\
Zero-shot Qwen2.5-VL      & 0.428 & 0.439 & 0.404 & 0.324 & 0.427 & 0.434 & 0.414 \\
Zero-shot Gemma-4-26B-A4B & 0.655 & 0.638 & 0.649 & 0.654 & 0.649 & 0.634 & 0.657 \\
Supervised CLIP regressor & 0.397 & 0.423 & 0.453 & 0.497 & 0.409 & 0.382 & 0.437 \\
\midrule
Auditor (Ours)            & 0.736 & 0.824 & 0.776 & 0.726 & 0.789 & 0.806 & 0.794 \\
Auditor + attention prior (Ours) & \textbf{0.764} & \textbf{0.841} & \textbf{0.801} & \textbf{0.777} & \textbf{0.822} & \textbf{0.828} & \textbf{0.824} \\
\midrule
\multicolumn{8}{l}{\textbf{(b) LISA-7B masks}} \\
\midrule
Native confidence         & 0.452 & 0.655 & 0.582 & 0.592 & 0.653 & 0.740 & 0.643 \\
Attention-PMass           & 0.706 & 0.691 & 0.654 & 0.698 & 0.647 & 0.710 & 0.684 \\
Zero-shot Qwen2.5-VL      & 0.451 & 0.463 & 0.454 & 0.407 & 0.469 & 0.457 & 0.457 \\
Zero-shot Gemma-4-26B-A4B & 0.573 & 0.603 & 0.615 & 0.638 & 0.617 & 0.565 & 0.620 \\
Supervised CLIP regressor & 0.444 & 0.468 & 0.444 & 0.475 & 0.423 & 0.410 & 0.450 \\
\midrule
Auditor (Ours)            & 0.722 & 0.774 & 0.762 & 0.690 & 0.733 & 0.790 & 0.761 \\
Auditor + attention prior (Ours) & \textbf{0.751} & \textbf{0.793} & \textbf{0.798} & \textbf{0.741} & \textbf{0.760} & \textbf{0.807} & \textbf{0.790} \\
\bottomrule
\end{tabular}}
\end{table}

\paragraph{Generalization beyond training data.}
We further evaluate on ReasonSeg and ConverSeg using masks from both unseen generators, X-SAM and LISA-7B, which adds shifts in language (and, for ReasonSeg, image distribution) to the generator shift. ConverSeg~\cite{sahoo2026conversational} asks for masks defined by affordances, functions, and physical reasoning. As shown in Table~\ref{tab:reasonseg-main}, with X-SAM masks our auditor reaches macro F1 scores of $0.736$ on ReasonSeg test and $0.794$ on ConverSeg, compared with $0.655$ for the strongest baseline on ReasonSeg (zero-shot Gemma) and $0.703$ on ConverSeg (Attention-PMass). On ConverSeg, the auditor has the highest macro F1 in all five concept categories with X-SAM masks, and in four of five with LISA masks; the exception is physics, where Attention-PMass is slightly higher ($0.698$ vs.\ $0.690$) until the attention prior is added ($0.741$). On LISA masks (Table~\ref{tab:reasonseg-main}), the auditor again has the best macro F1 on ReasonSeg test ($0.722$ vs.\ $0.706$ for Attention-PMass) and on ConverSeg ($0.761$ vs.\ $0.684$). \textbf{Under shifts in both language and images, the auditor remains the best method on both unseen generators.}

\begin{figure}[t]
\centering
\includegraphics[width=0.9\linewidth]{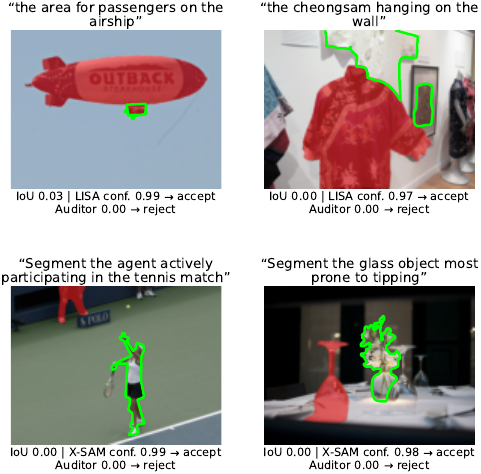}
\caption{\textbf{Confidently wrong masks caught by the auditor.} Top: ReasonSeg (LISA masks); bottom: ConverSeg (X-SAM masks). Red: generator mask; green: ground truth.}
\label{fig:reasonseg-converseg-qual}
\end{figure}

Overall, baselines tend to favor either recall or specificity, while the auditor balances both; Attention-PMass is the strongest baseline on ConverSeg and on ReasonSeg with LISA masks. \textbf{Our auditor generalizes to unseen generators and datasets with sophisticated referring expressions without adaptation}, and the attention prior improves it in every setting where it was evaluated. Explicitly supplying PMass improves macro F1 over the same auditor without this input: from 0.870 to 0.907 on SAM3-I/RefCOCO, from 0.741 to 0.783 on X-SAM/RefCOCO, from 0.736 to 0.764 on X-SAM/ReasonSeg test, from 0.873 to 0.892 on LISA/RefCOCO, from 0.722 to 0.751 on LISA/ReasonSeg test, and from 0.794 to 0.824 (X-SAM) and from 0.761 to 0.790 (LISA) on ConverSeg. Thus, grounding information derived from the pretrained backbone becomes more useful for verification when summarized and provided explicitly to the fine-tuned auditor.

\subsection{Use in Agentic Workflow}
\label{sec:res-agent}

\paragraph{Auditing masks in agentic workflow.}
We test whether the auditor helps in an agentic pipeline by placing
it inside SpatialClaw~\cite{cho2026spatialclawrethinkingactioninterface},
a tool-using agent that combines Gemma-4-26B-A4B with SAM3 for
segmentation. The task, on egocentric kitchen frames from EPIC-KITCHENS~\cite{damen2022rescaling}
VISOR~\cite{darkhalil2022visor}, is to segment \emph{the object touching the right hand}, or answer
``none'' when there is no such object. We use 500 frames from VISOR val:
400 where the right hand touches an object and 100 where the correct
answer is ``none'' (50 with a free hand, 50 with no visible right hand).
Before the agent returns a mask, the auditor scores it. If the estimated
IoU is below the auditor's accept threshold (the same threshold, calibrated on held-out RefCOCO-train samples, as in all other experiments), the mask is rejected and the agent tries again, up
to three rejections, after which the mask is accepted. Because hand--object
contact is not covered by RefCOCO, we fine-tune the auditor on VISOR \emph{train} (about 56K examples, one epoch), starting from our RefCOCO auditor and using the same prompt and objective. A prediction counts as correct if
its IoU with the ground truth object mask is at least $0.5$, or if the agent
correctly answers ``none''. As a reference for perfect mask-quality judgments,
we also report an oracle gate that rejects exactly
the masks whose true IoU is below $0.5$.

Adding the auditor raises the agent's success rate from $39.8\%$ to $47.4\%$ (Table~\ref{tab:spatialclaw}). It helps both when the hand touches an object ($38.3\% \rightarrow 43.2\%$) and when the correct answer is ``none'' ($46\% \rightarrow 64\%$), where rejecting masks of objects the hand does not touch pushes the agent toward ``none''. As a gate, the auditor reaches Recall $0.90$, Spec.\ $0.69$, and F1 $0.73$ on the masks the agent produces, versus $0.83$, $0.44$, and $0.56$ when the agent alone decides whether to re-query. 
These results suggest that more reliable rejection of incorrect masks contributes to improved downstream task performance.
The oracle reaches $54.0\%$, suggesting that
further improvements in verification accuracy
could yield additional downstream gains. Table~\ref{tab:spatialclaw-cost} shows that this gain comes at modest cost. The auditor is queried only $1.35$ times per image, and the retries it triggers add $2.7$ LLM calls per frame ($13.4$ vs.\ $10.7$). Each extra call yields $2.8$ points of success, more than the $2.3$ of the oracle gate, which also needs more than twice the additional prompt tokens ($+122$k vs.\ $+56$k). \textbf{Used as a gate, the auditor raises the success rate of the embodied agent without retraining it.}

\begin{table}[t]
\centering
\small
\setlength{\tabcolsep}{5pt}
\caption{\textbf{SpatialClaw on EPIC-KITCHENS VISOR val} (500 frames). Success rate (\%) and accept/reject quality of the gate (Recall, Spec., macro F1). Auditor fine-tuned on VISOR train. The oracle gate rejects exactly the masks with IoU $<0.5$, so its accept/reject scores are $1.00$ by construction (definitions in the supplementary material).}
\label{tab:spatialclaw}
\resizebox{\ifdim\width>\columnwidth\columnwidth\else\width\fi}{!}{%
\begin{tabular}{lcccccc}
\toprule
 & \multicolumn{3}{c}{Success (\%)} & \multicolumn{3}{c}{Accept/reject} \\
\cmidrule(lr){2-4}\cmidrule(lr){5-7}
Method & All & Contact & None & Recall & Spec. & F1 \\
\midrule
SpatialClaw & 39.8 & 38.3 & 46.0 & 0.83 & 0.44 & 0.56 \\
SpatialClaw + Auditor (Ours) & \textbf{47.4} & \textbf{43.2} & \textbf{64.0} & \textbf{0.90} & \textbf{0.69} & \textbf{0.73} \\
\midrule
SpatialClaw + Oracle & 54.0 & 50.7 & 67.0 & 1.00 & 1.00 & 1.00 \\
\bottomrule
\end{tabular}}
\end{table}

\begin{table}[!tb]
\centering
\small
\setlength{\tabcolsep}{5pt}
\caption{\textbf{Agent cost per frame} on VISOR val. Gain per call: success-rate gain per extra LLM call.}
\label{tab:spatialclaw-cost}
\resizebox{\ifdim\width>\columnwidth\columnwidth\else\width\fi}{!}{%
\begin{tabular}{lcccc}
\toprule
       & Success & LLM   & Prompt & Gain     \\
Method & (\%)    & calls & tokens & per call \\
\midrule
SpatialClaw                  & 39.8          & 10.7 & 135k & --   \\
SpatialClaw + Auditor (Ours) & \textbf{47.4} & 13.4 & 191k & \textbf{2.8} \\
\midrule
SpatialClaw + Oracle         & 54.0          & 16.8 & 257k & 2.3  \\
\bottomrule
\end{tabular}}
\end{table}

\subsection{Picking the Referred Instance}
\label{sec:res-instance}
A useful auditor should tell the referred object apart from other objects
of the same category. We test this on InstanceBench~\cite{instancebench2026}:
each image contains several objects of one category (for example, five
people), and the expression refers to exactly one of them (for example,
``the second person from the left''). We give the auditor the ground-truth
mask of every instance of that category overlayed over the image ($7.4$ on average) as candidates,
score each candidate separately, and select the one with the highest
estimated IoU. A pick is correct if it is the referred instance, so no
segmentation model is involved, and only the language decides. The RefCOCO-trained auditor is frozen and receives no training for instance selection. 
On the $5{,}636$ test expressions,
it selects the referred instance $65.3\%$ of the time ($79.4\%$ on COCO,
$50.7\%$ on out-of-domain Open Images), against $32.2\%$ for CLIP similarity,
$20.6\%$ for zero-shot Gemma-4-26B-A4B, $14.8\%$ for zero-shot Qwen2.5-VL, and
$16.5\%$ for chance (Table~\ref{tab:instancebench}; details in the supplementary material). Fig.~\ref{fig:instancebench} shows two examples, one from COCO and one from Open Images, in which the auditor gives the referred instance the highest estimated IoU, while CLIP similarity, zero-shot Qwen2.5-VL, and Gemma each pick a different instance of the same category. \textbf{Without any training for this task, the auditor picks the referred instance twice as often as CLIP similarity, also out of domain.}

\begin{table}[t]
\centering
\small
\setlength{\tabcolsep}{5pt}
\caption{\textbf{Picking the referred instance on InstanceBench} ($5{,}636$ expressions; top-1 accuracy, \%). Open Images is outside the auditor's training domain.}
\label{tab:instancebench}
\resizebox{\ifdim\width>\columnwidth\columnwidth\else\width\fi}{!}{%
\begin{tabular}{lccc}
\toprule
Method & COCO & Open Images & All \\
\midrule
Chance & 13.8 & 19.2 & 16.5 \\
Zero-shot Qwen2.5-VL & 12.0 & 17.6 & 14.8 \\
Zero-shot Gemma-4-26B-A4B & 18.7 & 22.5 & 20.6 \\
Supervised CLIP regressor & 31.0 & 27.1 & 29.1 \\
CLIP similarity & 36.7 & 27.4 & 32.2 \\
\midrule
Auditor (Ours) & \textbf{79.4} & \textbf{50.7} & \textbf{65.3} \\
\bottomrule
\end{tabular}}
\end{table}

\begin{figure}[t]
    \centering
    \includegraphics[width=0.8\linewidth]{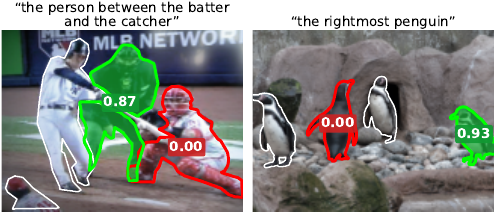}
    \caption{\textbf{Picking the referred instance on InstanceBench.} White: candidates; green: the auditor's pick (correct); red: the CLIP-similarity pick. Numbers: auditor IoU estimates. Left: COCO; right: Open Images.}
    \label{fig:instancebench}
\end{figure}

\subsection{Threshold-Free and Qualitative Analysis}
\label{sec:res-analysis}

\paragraph{Threshold-free discrimination.}We vary each method's acceptance threshold and compute the area under the ROC curve (AUROC), keeping the definition of a good mask fixed at true IoU $\geq 0.5$.
Table~\ref{tab:auroc} reports threshold-free discrimination: the auditor's AUROC is above all baselines reported in the table. The attention prior further raises the AUROC on all datasets. These results establish stronger aggregate discrimination between good and bad masks, independently of the selected acceptance threshold.

\begin{table}[hbtp]
\centering
\small
\setlength{\tabcolsep}{5pt}
\caption{\textbf{Threshold-free discrimination of good and bad masks.}
AUROC across in-domain, cross-generator, and cross-dataset
evaluations. Higher is better.}

\label{tab:auroc}
\resizebox{\ifdim\width>\columnwidth\columnwidth\else\width\fi}{!}{%
\begin{tabular}{lccc}
\toprule
Method & SAM3-I & X-SAM & ReasonSeg test \\
\midrule
Native confidence
    & 0.809 & 0.725 & 0.652 \\
Attention-PMass
    & 0.785 & 0.732 & 0.668 \\
Zero-shot Qwen2.5-VL
    & 0.508 & 0.502 & 0.517 \\
CLIP similarity
    & 0.520 & 0.522 & 0.585 \\
Supervised CLIP regressor
    & 0.787 & 0.739 & 0.509 \\
\midrule
Auditor (Ours)
    & 0.897 & 0.797 & 0.755 \\
Auditor + attention prior (Ours)
    & \textbf{0.935} & \textbf{0.827} & \textbf{0.775} \\
\bottomrule
\end{tabular}}
\end{table}

\paragraph{Qualitative examples.}
Fig.~\ref{fig:reasonseg-converseg-qual} shows masks from unseen generators and datasets in which the generator segments a related but wrong object (the whole airship instead of its passenger gondola, a line judge instead of the tennis player) with confidence $0.97$--$0.99$, while the auditor estimates an IoU of $0.00$ and rejects the mask. More examples, including in-domain SAM3-I masks, are in the supplementary material. \textbf{Independent verification catches confidently wrong object selections that native confidence misses.}

\section{Analysis}
\label{sec:analysis}

We examine how PMass relates to mask quality, how our curated training
data affects performance, and whether the auditor genuinely uses the
referring expression when evaluating a mask.

\begin{figure}[hbtp]
    \centering
    \includegraphics[width=\linewidth]
        {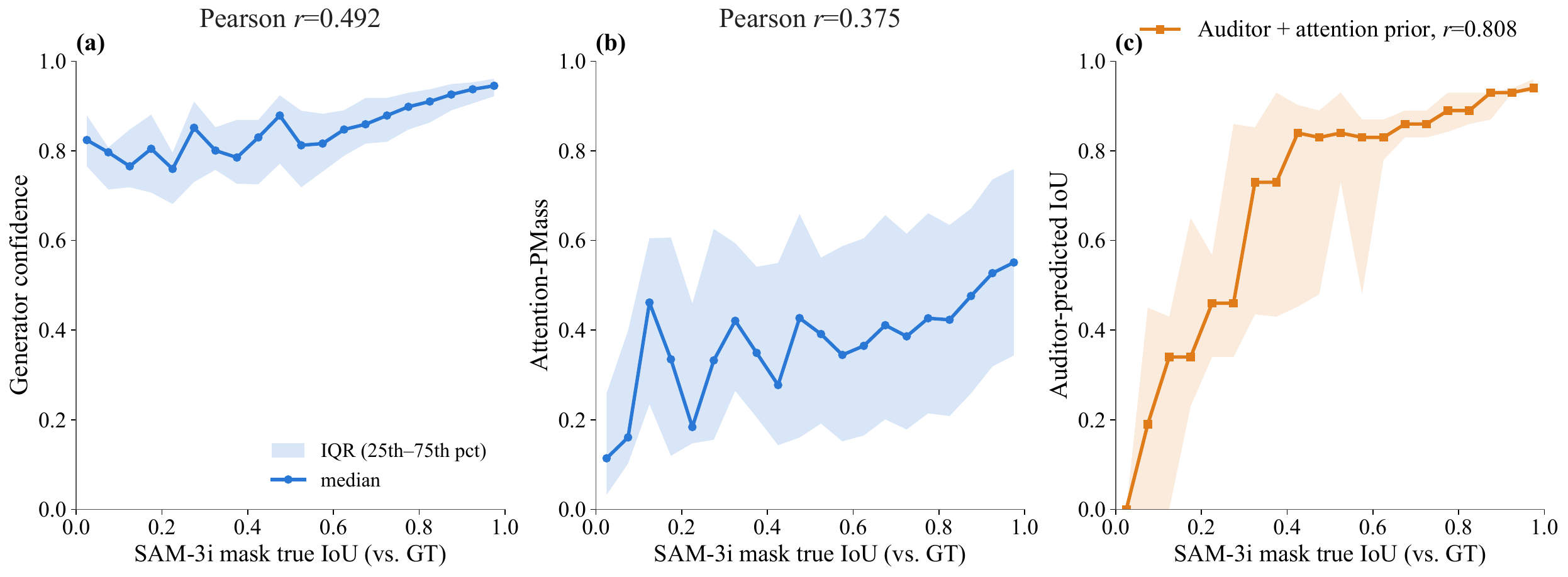}
    \caption{\textbf{Mask-quality signals vs.\ true IoU} on RefCOCO val. Lines show binned medians; shaded regions show interquartile ranges.}
    \label{fig:quality-signals}
    \vspace{-3mm}
\end{figure}

\paragraph{Comparison of mask-quality signals.}
Fig.~\ref{fig:quality-signals} compares native confidence,
PMass, and our auditor with attention-prior against true mask IoU from RefCOCO val data.
On the evaluated SAM3-I predictions, many low-IoU masks receive high native confidence, with scores concentrated around $0.8$. Thus, a high native score is not reliable evidence of mask correctness in this setting. 
PMass assigns lower but
more variable scores and generally increases with IoU,
providing a proxy for how well the mask matches the object
described by the text. In contrast, the attention-prior
auditor produces quality estimates that better follow the true IoU
distribution, assigning lower scores to poor masks and higher
scores to accurate masks. This results in a stronger correlation
with true IoU ($r=0.808$).

\paragraph{Effect of training-data construction.}
Training on our curated set instead of the full SAM3-I mask pool gives nearly the same macro F1 on RefCOCO ($0.870$ vs.\ $0.869$) but shifts the operating point toward rejecting bad masks, and on ReasonSeg test it improves macro F1 from $0.662$ to $0.736$ (details in the supplementary material).

\paragraph{Does the auditor use the referring expression?}
To test whether the auditor uses language, we build 1,500 text-swap pairs from RefCOCO: the image and mask stay fixed, and the expression is replaced by one describing a different object in the same image, with the true IoU recomputed for that object. The auditor's mean predicted IoU drops from $0.801$ to $0.081$ (Table~\ref{tab:text-swap}), following the true IoU ($0.753$ to $0.041$), and its predictions correlate with the new object's true IoU ($r=0.669$) rather than the original object's ($r=-0.356$).
\textbf{These results show that the auditor uses the referring
expression to assess whether the mask covers the specified
object, rather than relying only on the image and candidate
mask.}

\begin{table}[hbtp]
\centering
\small
\setlength{\tabcolsep}{8pt}
\caption{\textbf{Text-swap evaluation on 1,500 pairs.} The image and candidate mask are fixed; only the referring expression changes to another object.}
\label{tab:text-swap}
\resizebox{\ifdim\width>\columnwidth\columnwidth\else\width\fi}{!}{%
\begin{tabular}{lcc}
\toprule
Metric & Original referent & Swapped referent \\
\midrule
Mean predicted IoU & 0.801 & 0.081 \\
Mean true IoU      & 0.753 & 0.041 \\
\midrule
Correlation with swapped predictions ($r$)
    & $-0.356$ & $+0.669$ \\
\bottomrule
\end{tabular}}
\end{table}

\vspace{-3mm}
\section{Related Work}
\label{sec:related}
\vspace{-2mm}

\paragraph{Language-Grounded Segmentation.}
Referring-expression methods~\cite{yu2016modeling,hu2016segmentation} and vision-language models~\cite{radford2021learning,kamath2021mdetr,luddecke2022clipseg,subramanian2022reclip} established text-guided localization. SAM, SegGPT, and SAM 3~\cite{SAM2023,wang2023seggpt,carion2026sam3} advanced general-purpose segmentation, and LISA, GLaMM, GSVA, PSALM, SAM3-I, and X-SAM~\cite{lai2024lisa,rasheed2024glamm,xia2024gsvageneralizedsegmentationmultimodal,zhang2024psalm,li2026sam3isegmentinstructions,wang2026xsamsegmentsegmentation} couple MLLMs with segmentation. We instead verify the masks such models produce.

\paragraph{Segmentation Quality Assessment.}
Mask Scoring R-CNN~\cite{huang2019mask} predicts mask IoU, and Reverse Classification Accuracy and In-Context RCA~\cite{valindria2017reverse,cosarinsky2025incontext} estimate quality without ground truth. None of them checks whether the mask matches a referring expression, yet \textbf{a mask may delineate an object cleanly while selecting the wrong referent.}

\paragraph{Multimodal Auditing and Attention.}

The closest work, MQA-RefAVS~\cite{zhou2026audit}, fine-tunes a 7B MLLM to assess masks for language-referred audio-visual segmentation. Its main quality-assessment benchmark uses masks constructed from one dataset's ground truth, while its downstream correction experiments also use actual segmentation-model predictions.
Our emphasis is on verification within a broader agentic workflow: we evaluate whether gating segmentation outputs improves downstream task success, beyond improving the masks themselves. For image-based referring segmentation, we also systematically evaluate audit accuracy on real outputs from unseen generators (X-SAM and LISA) and datasets (ReasonSeg and ConverSeg), with acceptance thresholds calibrated on held-out training data. We additionally investigate an attention-derived grounding prior and language sensitivity through same-category instance selection and text swaps.  Attention has been used for segmentation, grounding, and vision-language alignment~\cite{wu2025f,kang2025your,aflalo2025fivlframeworkimprovedvisionlanguage}; we use attention mass as a mask-quality signal and as a prior for the auditor.

\vspace{-3mm}
\section{Conclusion}
\vspace{-2mm}

We introduced an independent MLLM-based auditor for verifying language-grounded segmentation masks without access to ground truth or generator-specific information. Our results show that task-specific training improves verification over native confidence scores and zero-shot MLLM judges, while an attention-derived grounding signal provides further gains. The auditor generalizes to unseen segmentation models and datasets without retraining, and its judgments reflect the intended referent rather than mask geometry alone. After domain-specific adaptation, integrating the auditor into SpatialClaw shows that better mask acceptance can improve downstream task success.

\section*{LLM Usage Statement}
ChatGPT (OpenAI) was used to assist with language editing, manuscript organization, and improving the clarity of technical explanations and experimental discussions. All methodological decisions, experimental results, and scientific conclusions were independently reviewed and verified by the authors.

{
    \small
    \bibliographystyle{ieeenat_fullname}
    \bibliography{main}
}

\clearpage
\appendix
\input{appendix}

\end{document}

%% file: appendix.tex
\section{Appendix}

This supplementary material provides the results and details
referred to in the main paper.
Sections~\ref{app:reasonseg}--\ref{app:instancebench}
provide additional results on ReasonSeg and ConverSeg
and details of instance selection on InstanceBench.
Section~\ref{app:precision} reports the precision of
accepted masks.
Section~\ref{app:training-data} compares training sets,
Section~\ref{app:qualitative} shows further qualitative
examples, and Section~\ref{app:mqa} evaluates the released
MQA-RefAVS auditor.
Section~\ref{app:experimental-details} describes training,
evaluation, accept thresholds (Sec.~\ref{app:thresholds}),
the attention-mass computation (Sec.~\ref{app:pmass}),
and the baseline implementations
(Sec.~\ref{app:baselines}).

\subsection{Additional ReasonSeg Results}
\label{app:reasonseg}
Table~\ref{tab:reasonseg-full} reports additional
quality-estimation metrics on ReasonSeg test with
X-SAM masks. Every method is evaluated at its
calibrated threshold (Appendix~\ref{app:thresholds}).
Calibrated scores for the ReasonSeg validation split
are not available for these checkpoints, so we report
the test split only. The attention prior improves
macro F1 from $0.736$ to $0.764$, although the base
auditor has slightly lower MAE and higher Pearson
correlation.

\begin{table}[hbtp]
\centering
\small
\setlength{\tabcolsep}{4pt}
\caption{\textbf{Additional ReasonSeg test results.}
All masks are generated by X-SAM. The auditors are
trained only on curated SAM3-I masks from RefCOCO train.
Best MAE, Pearson correlation, and macro F1 are bold.}
\label{tab:reasonseg-full}
\resizebox{\ifdim\width>\columnwidth\columnwidth\else\width\fi}{!}{%
\begin{tabular}{lcccc}
\toprule
Method & MAE & Pearson $r$ & Spec. & Macro F1 \\
\midrule
Native confidence
    & 0.338 & 0.303 & 0.914 & 0.488 \\
Attention-PMass
    & 0.336 & 0.316 & 0.448 & 0.643 \\
CLIP similarity
    & 0.412 & 0.191 & 0.099 & 0.433 \\
Zero-shot Qwen2.5-VL
    & 0.387 & 0.088 & 0.102 & 0.428 \\
Supervised CLIP regressor
    & 0.376 & -0.003 & 0.818 & 0.397 \\
\midrule
Auditor (Ours)
    & \textbf{0.263} & \textbf{0.515}
    & 0.746 & 0.736 \\
Auditor + attention prior (Ours)
    & 0.270 & 0.496 & 0.776
    & \textbf{0.764} \\
\bottomrule
\end{tabular}}
\end{table}

\subsection{Additional ConverSeg Results}
\label{app:converseg}
ConverSeg (Sahoo and Gkioxari, CVPR 2026) contains 1{,}687 prompt--mask pairs on COCO images (1{,}194 seeded with SAM2 and verified by a vision-language model, 493 human-annotated). X-SAM returned no mask for 11 samples, which we exclude, and one sample appears twice in the released file and is counted once. This leaves 1{,}675 samples ($899$ good and $776$ bad masks; mean IoU $0.501$) on 316 distinct images, none of which occur in our training set. Prompts are used as written. For Attention-PMass, the sentence is first shortened to its target noun phrase with the base Qwen2.5-VL. Table~\ref{tab:converseg-full} reports additional
quality-estimation metrics for X-SAM masks at the
frozen thresholds, and
Table~\ref{tab:converseg-concept} breaks the correlation
with true IoU down by concept. The auditor has the highest correlation in every concept, with physics the weakest ($r=0.475$) but still above the strongest baseline ($0.394$).

\begin{table}[hbtp]
\centering
\small
\setlength{\tabcolsep}{3pt}
\caption{\textbf{Additional ConverSeg results} (X-SAM masks, 1{,}675 samples). Native confidence is thresholded on X-SAM's own RefCOCO-train masks ($0.973$); all other thresholds are the frozen RefCOCO-train thresholds. Best MAE, Pearson correlation, and macro F1 are bold.}
\label{tab:converseg-full}
\resizebox{\ifdim\width>\columnwidth\columnwidth\else\width\fi}{!}{%
\begin{tabular}{lccccc}
\toprule
Method & MAE & Pearson $r$ & Recall & Spec. & Macro F1 \\
\midrule
Native confidence (X-SAM)      & 0.389 & 0.295 & 0.519 & 0.798 & 0.645 \\
Attention-PMass (resolved query) & 0.313 & 0.437 & 0.780 & 0.625 & 0.703 \\
CLIP similarity                & 0.436 & 0.195 & 0.902 & 0.165 & 0.473 \\
Zero-shot Qwen2.5-VL           & 0.402 & 0.067 & 0.949 & 0.077 & 0.414 \\
Supervised CLIP regressor      & 0.384 & 0.091 & 0.176 & 0.847 & 0.437 \\
\midrule
Auditor (Ours)                 & \textbf{0.214} & \textbf{0.627} & 0.792 & 0.798 & \textbf{0.794} \\
\bottomrule
\end{tabular}}
\end{table}

\begin{table}[hbtp]
\centering
\small
\setlength{\tabcolsep}{3pt}
\caption{\textbf{ConverSeg correlation with true IoU by concept} (Pearson $r$). The auditor is highest in every concept.}
\label{tab:converseg-concept}
\resizebox{\ifdim\width>\columnwidth\columnwidth\else\width\fi}{!}{%
\begin{tabular}{lccccc}
\toprule
Concept & $n$ & Auditor & PMass & X-SAM conf. & CLIP sim. \\
\midrule
Entities     & 436 & \textbf{0.692} & 0.454 & 0.289 & 0.306 \\
Affordances  & 383 & \textbf{0.608} & 0.430 & 0.279 & 0.130 \\
Physics      & 256 & \textbf{0.475} & 0.394 & 0.315 & 0.184 \\
Relations    & 337 & \textbf{0.626} & 0.444 & 0.260 & 0.198 \\
Spatial      & 263 & \textbf{0.637} & 0.399 & 0.282 & 0.157 \\
\bottomrule
\end{tabular}}
\end{table}

\subsection{Instance Selection on InstanceBench}
\label{app:instancebench}

Each InstanceBench test expression comes with the ground-truth masks of all instances of the referred category (at least $2$, mean $7.4$, median $6$), so no segmentation model is involved. The frozen auditor (no fine-tuning, no threshold) scores every candidate with the image, the full expression, and the candidate overlay, and its pick is the candidate with the highest estimated IoU; tied top scores share credit. All baselines score the same candidates. We use the two core expressions of every target with a complete inventory: $2{,}840$ targets and $5{,}636$ expressions ($41{,}600$ candidate masks), after excluding $27$ COCO images that are in the auditor training set and $44$ expressions with invalid masks. Chance is the mean of $1/\#$candidates. Zero-shot Qwen2.5-VL and Gemma-4-26B-A4B give tied top scores on most expressions (zero-shot Qwen on almost all, Gemma on $73\%$), which is why they are near chance. By expression type, the auditor reaches $85.3\%$ on plain visual descriptions, $65.1\%$ on single-anchor relations, $62.4\%$ on ordinal or extremal selection, $55.8\%$ on multi-anchor relations, and $43.8\%$ on negation; with $11$ or more candidates (chance $7.8\%$) it still reaches $63.0\%$.

\subsection{Precision of Accepted Masks}
\label{app:precision}
A downstream system only sees the masks that the auditor accepts, so the share of accepted masks that are actually good matters directly. Table~\ref{tab:precision} gives this precision for every method at its calibrated threshold, together with the share of good masks in each set (the precision of accepting everything). The auditor has the highest precision on all five sets shown. On ConverSeg with LISA masks, the supervised CLIP regressor comes close ($0.744$ vs.\ $0.774$), but it accepts only $160$ of $1{,}685$ masks (recall $0.138$, vs.\ $0.750$ for the auditor). Precision should therefore be read together with recall (main-paper tables). Precision is computed from per-sample scores.

\begin{table*}[t]
\centering
\small
\caption{\textbf{Precision of accepted masks} (share of accepted masks with true IoU $\geq 0.5$) at the calibrated thresholds. All: precision when every mask is accepted (share of good masks). Native confidence uses each generator's own threshold.}
\label{tab:precision}
\resizebox{\textwidth}{!}{%
\begin{tabular}{llccccccc}
\toprule
Dataset & Generator & All & Native conf. & Attention-PMass & CLIP sim. & Zero-shot Qwen2.5-VL & CLIP regressor & Auditor (Ours) \\
\midrule
RefCOCO   & SAM3-I & 0.862 & 0.919 & 0.913 & 0.869 & 0.862 & 0.904 & \textbf{0.964} \\
RefCOCO   & X-SAM  & 0.944 & 0.966 & 0.963 & 0.946 & 0.945 & 0.959 & \textbf{0.974} \\
ReasonSeg & LISA   & 0.432 & 0.470 & 0.613 & 0.455 & 0.459 & 0.557 & \textbf{0.704} \\
ConverSeg & X-SAM  & 0.537 & 0.748 & 0.707 & 0.556 & 0.544 & 0.570 & \textbf{0.819} \\
ConverSeg & LISA   & 0.510 & 0.618 & 0.666 & 0.517 & 0.529 & 0.744 & \textbf{0.774} \\
\bottomrule
\end{tabular}}
\end{table*}

\subsection{Effect of Training Data}
\label{app:training-data}
Table~\ref{tab:training-data} compares the same auditor
trained on the full SAM3-I mask pool from RefCOCO train
and on our curated training set, each at its own calibrated threshold. On RefCOCO, the two reach nearly identical macro F1 on SAM3-I ($0.869$ vs.\ $0.870$) and on X-SAM ($0.745$ vs.\ $0.741$), but curated training shifts the operating point toward rejecting bad masks (specificity $0.774$ vs.\ $0.684$ and $0.561$ vs.\ $0.458$). On ReasonSeg test, curated training improves macro F1 from $0.662$ to $0.736$ and specificity from $0.564$ to $0.746$, while recall decreases from $0.762$ to $0.728$. Curated training therefore makes the auditor more effective at rejecting incorrect masks, at a small cost in recall.

\begin{table}[hbtp]
\centering
\small
\setlength{\tabcolsep}{4pt}
\caption{\textbf{Effect of training data.} Auditors trained on the full SAM3-I pool (Full) or on our curated set (Curated), each at its own calibrated threshold.}
\label{tab:training-data}
\resizebox{\ifdim\width>\columnwidth\columnwidth\else\width\fi}{!}{%
\begin{tabular}{llccc}
\toprule
Benchmark & Training & Recall & Spec. & Macro F1 \\
\midrule
\multirow{2}{*}{SAM3-I / RefCOCO}
  & Full    & 0.985 & 0.684 & 0.869 \\
  & Curated & 0.964 & \textbf{0.774} & \textbf{0.870} \\
\midrule
\multirow{2}{*}{X-SAM / RefCOCO}
  & Full    & 0.981 & 0.458 & \textbf{0.745} \\
  & Curated & 0.963 & \textbf{0.561} & 0.741 \\
\midrule
\multirow{2}{*}{X-SAM / ReasonSeg test}
  & Full    & 0.762 & 0.564 & 0.662 \\
  & Curated & 0.728 & \textbf{0.746} & \textbf{0.736} \\
\bottomrule
\end{tabular}}
\end{table}

\subsection{Additional Qualitative Examples}
\label{app:qualitative}
\begin{figure}[t]
\centering
\includegraphics[width=\linewidth]{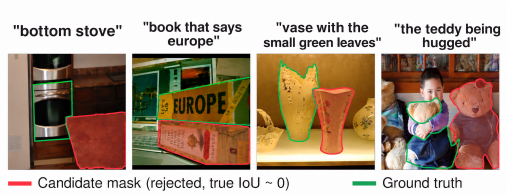}
\caption{\textbf{High-confidence wrong masks rejected by the auditor} (RefCOCO val, SAM3-I). SAM3-I confidence is $0.90$--$0.95$ and true IoU is near zero; the auditor predicts $0.00$ for all four. Red: candidate; green: ground truth.}
\label{fig:app-qualitative-rejection}
\end{figure}

\begin{figure}[t]
\centering
\includegraphics[width=\linewidth]{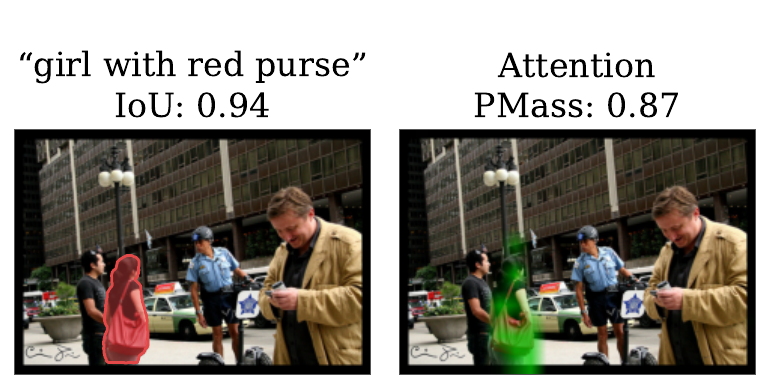}
\caption{\textbf{Attention inside the candidate mask}, second example. Left: SAM3-I mask; right: language-conditioned attention. PMass is the share of attention inside the mask.}
\label{fig:app-pmass}
\end{figure}

Figure~\ref{fig:app-qualitative-rejection} shows four SAM3-I masks on RefCOCO val that the generator accepts with high confidence but that cover the wrong object; the auditor rejects all four. Figure~\ref{fig:app-pmass} gives a second example of the language-conditioned attention used for PMass.

\subsection{MQA-RefAVS Auditor on Our Masks}
\label{app:mqa}
We ran the released MQ-Auditor checkpoint of MQA-RefAVS on our masks. The model is built for language-referred audio-visual segmentation and requires a video, an audio track, the expression, and a candidate mask. Our benchmarks have neither video nor audio, so we used two input variants: the image repeated ten times as a static video with a shared silent audio track, and no audio or video at all. These are diagnostic adaptations to a different input modality; neither evaluates the model in its intended audio-visual setting. The IoU estimate is read from the model's output; replies without a parsable estimate are excluded ($14$--$15\%$ with the static video, $22$--$45\%$ without audio or video). The accept threshold is chosen like for every other method, by maximizing macro F1 on held-out RefCOCO-train masks. It comes out at $0$, so the model accepts every mask (specificity $0$). For the static-video and silent-audio adaptation, Table~\ref{tab:mqa} shows near-chance discrimination (AUROC $0.472$--$0.540$) and weak correlation with true IoU ($r=-0.050$ to $0.062$) among parsed replies. Without audio or video the results are similar or worse (AUROC $0.468$--$0.479$). Its replies also often degenerate into repeated tags.

\begin{table}[t]
\centering
\small
\setlength{\tabcolsep}{3pt}
\caption{\textbf{Released MQA-RefAVS auditor on our masks} (static video and silent audio; parsed replies only).}
\label{tab:mqa}
\resizebox{\columnwidth}{!}{%
\begin{tabular}{lcccccc}
\toprule
Set & $n$ parsed & MAE & $r$ & AUROC & Spec. & Macro F1 \\
\midrule
SAM3-I / RefCOCO val & 2{,}149 / 2{,}500 & 0.555 & 0.002 & 0.498 & 0.000 & 0.464 \\
X-SAM / RefCOCO val & 2{,}155 / 2{,}500 & 0.502 & 0.062 & 0.540 & 0.000 & 0.487 \\
X-SAM / ReasonSeg test & 653 / 770 & 0.470 & $-0.050$ & 0.472 & 0.000 & 0.348 \\
\bottomrule
\end{tabular}}
\end{table}

\subsection{Additional Experimental Details}
\label{app:experimental-details}

\paragraph{Training Configuration.}
We fine-tune Qwen2.5-VL-7B-Instruct using LoRA with
rank $64$, alpha $128$, and dropout $0.05$. LoRA is
applied to the language model's linear layers.
The vision encoder remains frozen, while the
vision--language projector is fully fine-tuned.

Training uses the standard next-token prediction
objective, AdamW, a learning rate of $2 \times 10^{-5}$,
a linear learning-rate schedule,
a warmup ratio of $0.03$, and bf16 precision.
We train for one epoch using two NVIDIA A100 80GB
GPUs, with a per-device batch size of $8$ and
gradient accumulation of $8$, giving an effective
batch size of $128$. Images are processed using
Qwen2.5-VL's default dynamic-resolution processor.

\paragraph{Training-Set Construction.}
Our original training pool contains $118{,}624$
SAM3-I predictions from RefCOCO train:
$102{,}761$ good masks (IoU $\geq 0.5$) and
$15{,}863$ bad masks (IoU $<0.5$).
True IoU is computed directly from the predicted
and ground-truth masks using \texttt{pycocotools}.

We construct a curated set of $82{,}243$ examples,
consisting of $51{,}380$ randomly selected good
masks, all $15{,}863$ natural bad masks, and
$15{,}000$ synthetic bad masks.

Synthetic masks are generated by perturbing
correct SAM3-I predictions. We apply six types
of corruption: truncation, region removal, spatial shifts, region addition, erosion, and dilation. Original masks used to generate
perturbations are excluded from the sampled
good-mask records. The $5{,}000$ held-out samples used for threshold calibration (Appendix~\ref{app:thresholds}) are disjoint from this curated training set.

The attention-prior auditor uses the same curated
training examples, with an additional PMass score
included in each prompt. For synthetic examples,
PMass is recomputed using the perturbed mask.

\paragraph{VISOR adaptation.}
For the embodied-agent experiment we fine-tune the auditor on EPIC-KITCHENS VISOR train for the query \textit{the object touching the right hand}. From the 115 training videos we build $56{,}496$ training records from $28{,}125$ frames, covering every usable training frame. The target is the true IoU against the object the right hand touches, and zero when the hand touches nothing or is not visible. About $40\%$ of the records are good masks: the exact object mask and perturbed versions of it (IoU $0.5$--$0.97$). The remaining records are bad masks of four kinds: perturbed masks of the touched object with partial overlap (IoU $0.2$--$0.5$), the object touched by the left hand, objects near the right hand, and the hand itself, plus masks of other objects on frames where the correct answer is none. Training starts from our RefCOCO auditor with the same prompt, LoRA configuration, and objective, with learning rate $10^{-5}$, one epoch ($442$ steps), and an effective batch size of $128$. Frames and masks are downscaled to $854\times480$, and the same downscaling is applied when the agent queries the auditor. Evaluation uses $500$ VISOR val frames, which are not used for training. Over these $500$ frames, the gain in success rate over the agent alone is $+7.6$ percentage points (95\% bootstrap CI $[+3.4, +11.8]$).

\paragraph{VISOR agent evaluation.}
We use $500$ VISOR val frames ($400$ with a touched object, $50$ with a free hand, $50$ with no visible hand). A prediction is a success if its IoU with the touched object is at least $0.5$ or if the agent correctly answers ``none''. All rows use the same agent and budget: Gemma-4-26B at temperature $0$, at most $30$ steps, $30$ failures, and $600$\,s per sample. Recall, Spec., and F1 (macro over good and bad masks) are measured over every mask the agent produces; a mask is good if its IoU with the ground-truth object is at least $0.5$ (all masks on ``none'' frames are bad). For the gated rows they score the gate's own accept/reject judgement at its threshold on every submitted mask; the fourth submission after three rejections is accepted regardless and is not counted as a judgment. The oracle rejects exactly the masks with IoU $<0.5$, so its $1.00$ values hold by construction. Because the agent alone has no explicit gate, we infer its accept/reject decisions from its subsequent behavior: a mask counts as rejected if the agent calls SAM3 again for the target afterwards, and as accepted if it is the last one before the answer. For the agent-alone baseline, recall, specificity, and macro F1 are computed from a separate run that records all SAM3 masks. This run achieves $40.0\%$ task success, compared with the $39.8\%$ reported from the original run.

The auditor adds about $3$ LLM calls and $56$k prompt tokens per frame through retries ($13.4$ vs.\ $10.7$ calls, $191$k vs.\ $135$k tokens; $1.35$ auditor evaluations per frame, $676$ masks over $500$ frames). The oracle makes $16.8$ calls and $257$k tokens. We do not report seconds because the runs shared servers.

\paragraph{Inference and Evaluation.}

All auditor variants and the zero-shot Qwen2.5-VL
baseline use the same prompt format. The model receives
the original image, the candidate mask overlay, and the
referring expression, and is asked to estimate the IoU
between the candidate mask and the unseen ground-truth
mask.

The model is instructed that errors may include missing
object regions, including extra regions, or selecting the
wrong object. It outputs a JSON object containing the
estimated IoU and confidence score.

Training targets use the true IoU rounded to two decimal
places and a fixed confidence of $0.9$. At inference
time, we extract the predicted IoU from the response
and clip it to $[0,1]$.

For the main RefCOCO validation experiments, we use
the full validation split, comprising 10{,}834
referring-expression samples.
The diagnostic evaluation of the released
MQA-RefAVS auditor is conducted on a subset of
2{,}500 RefCOCO validation samples.

\subsubsection{Accept Thresholds}
\label{app:thresholds}
Table~\ref{tab:thresholds} lists the thresholds used
for accept--reject decisions. Each threshold is selected
by maximizing macro F1 on 5{,}000 held-out RefCOCO-train
samples that are disjoint from the training data of
all learned verification methods.

A mask is labeled good when its IoU with the ground-truth mask corresponding to the referring expression is at least
$0.5$ and accepted when its predicted score is at
least the method-specific threshold.
The learned and zero-shot scores are calibrated on
SAM3-I masks, while native confidence is calibrated
on masks produced by the corresponding generator.
All thresholds are fixed before evaluation on the
target datasets.

\begin{table}[hbtp]
\centering
\small
\setlength{\tabcolsep}{6pt}
\caption{\textbf{Accept thresholds} selected on held-out RefCOCO-train samples.}
\label{tab:thresholds}
\begin{tabular}{lc}
\toprule
Method & Threshold \\
\midrule
Native confidence, SAM3-I & 0.832 \\
Native confidence, X-SAM & 0.973 \\
Native confidence, LISA (mean mask prob.) & 0.786 \\
Native confidence, LISA (SAM IoU head) & 0.695 \\
Attention-PMass & 0.138 \\
CLIP similarity & 0.152 \\
Zero-shot Qwen2.5-VL & 0.600 \\
Supervised CLIP regressor & 0.646 \\
Zero-shot Gemma-4-26B-A4B & 0.050 \\
\midrule
Auditor (Ours) & 0.390 \\
Auditor + attention prior (Ours) & 0.360 \\
\bottomrule
\end{tabular}
\end{table}

\subsubsection{Attention-PMass Details}
\label{app:pmass}

\paragraph{Attention Head Selection.}
We select the PMass attention head in two phases using
two disjoint RefCOCO training splits. First, we rank all
784 attention heads by their average PMass computed
inside ground-truth masks. This phase does not use
generated masks or IoU information. Layer 16, head 1
achieves the highest average PMass (0.486).

In the second phase, we evaluate the shortlisted heads
using SAM3-I-generated candidate masks. For each head,
we compute PMass within the candidate mask and measure
its correlation with the true IoU. Layer 16, head 1
achieves the highest correlation (Pearson $r=0.313$,
Spearman $\rho=0.271$) and is used in all experiments.

We also compare different language-token aggregation
strategies. Averaging attention over content words
(nouns, proper nouns, adjectives, and verbs) provides
the best performance compared with whole-prompt or
whole-expression aggregation. Using additional heads
does not improve performance, so we use a single
attention head for simplicity.

\paragraph{PMass Computation.}
PMass is computed using the original, frozen
Qwen2.5-VL-7B-Instruct model. We use spaCy to select
content-bearing words from the referring expression,
including nouns, proper nouns, adjectives, and verbs.

For each selected language token, we calculate the
fraction of its visual attention that falls inside the
candidate mask and average these fractions across the
selected tokens. A visual token is considered inside
the mask when more than $50\%$ of its corresponding
image patch is covered.

PMass is calculated separately for each candidate mask
without using ground truth at inference time.

\subsubsection{Baseline Implementation}
\label{app:baselines}

\paragraph{Native confidence.}
We use the confidence score directly provided
by SAM3-I or X-SAM, without modification. For LISA we use the mean foreground probability inside the predicted mask, and, in the full results, the SAM decoder's IoU head.

\paragraph{Attention-PMass.}
We use PMass from layer 16, head 1 of the
frozen Qwen2.5-VL model as a standalone
mask-quality score, without fine-tuning.

\paragraph{CLIP similarity.}
We compute cosine similarity between the
referring expression and the masked foreground
using CLIP ViT-L/14. Pixels outside the
candidate mask are replaced with gray.
This baseline requires no training.

\paragraph{Zero-shot Qwen2.5-VL.}
We use the original Qwen2.5-VL-7B-Instruct
without fine-tuning, with the same two-image
prompt and response-parsing procedure as
our auditor.

\paragraph{Supervised CLIP regressor.}
We extract frozen CLIP ViT-L/14 embeddings
from the original image, masked foreground,
and referring expression. These features,
together with the mask-area fraction, are
passed to a two-layer MLP with a hidden
dimension of $512$, GELU activation,
dropout of $0.1$, and a sigmoid output.

Only the MLP is trained, using the original
$118{,}624$ SAM3-I training examples for
two epochs. We use Adam with batch size $96$,
learning rate $10^{-3}$, weight decay
$10^{-4}$, and Smooth-L1 loss.

\paragraph{Zero-shot Gemma.}
Gemma-4-26B-A4B is queried directly, without tools, with the original image, the mask overlay, and the referring expression, and returns an IoU estimate and an accept decision. It was prompted to accept a mask when the estimated IoU is at least $0.5$. We instead threshold its IoU estimate like the other methods, on the same held-out RefCOCO-train split, by maximizing macro F1. The selected threshold is $0.05$, so a mask is rejected only when Gemma estimates an IoU close to $0$. On RefCOCO val this raises macro F1 from $0.528$ to $0.560$, still far below the auditor ($0.870$). MAE and correlation are computed from the IoU estimates. Samples without a parsable answer are excluded from its rows ($14$ on SAM3-I RefCOCO val; $4$--$19$ on each of the other sets).